%% file: main.tex
\pdfoutput=1
\documentclass[journal]{IEEEtran}

\usepackage{amsmath,amssymb,amsfonts}
\usepackage{bm}
\usepackage{mathtools}
\usepackage{algorithm}
\usepackage{algorithmic}
\usepackage{array}
\usepackage{booktabs}
\usepackage{multirow}
\usepackage[caption=false,font=normalsize,labelfont=sf,textfont=sf]{subfig}
\usepackage{textcomp}
\usepackage{stfloats}
\usepackage{url}
\usepackage{verbatim}
\usepackage{graphicx}
\usepackage{cite}
\usepackage{xcolor}
\usepackage{colortbl}
\usepackage{makecell}
\usepackage{pifont}
\usepackage{placeins}
\usepackage{balance}
\usepackage[hidelinks]{hyperref}

\newif\ifcolorrefs
\colorrefsfalse

\newcommand{\xmark}{\ding{55}}

\graphicspath{{fig/}}

\begin{document}

\title{Grounding-TTA: Test-Time Adaptation for Visual Grounding with Adaptive Bi-Contextual Self-Consistency Learning}

\author{
    Xianbin Yang,
    Yifan Xu,
    Linhui Xiao,
    Jianhao Huang,
    Xiaoshan Yang,
    and Changsheng Xu,~\IEEEmembership{Fellow,~IEEE}%
    \thanks{(\textit{Corresponding authors: Linhui Xiao and Xiaoshan Yang.})}%
    \thanks{Xianbin Yang, Jianhao Huang, Xiaoshan Yang, and Changsheng Xu are with the State Key Laboratory of Multimodal Artificial Intelligence Systems (MAIS), Institute of Automation, Chinese Academy of Sciences (CASIA), Beijing 100190, China, also with the Peng Cheng Laboratory (PCL), Shenzhen 518066, China, and also with the School of Artificial Intelligence, University of Chinese Academy of Sciences (UCAS), Beijing 100049, China (e-mail: yangxianbin2025@ia.ac.cn; huangjianhao2025@ia.ac.cn; xiaoshan.yang@nlpr.ia.ac.cn; csxu@nlpr.ia.ac.cn).}%
    \thanks{Yifan Xu is with the King Abdullah University of Science and Technology (KAUST), Thuwal 23955, Saudi Arabia.}%
    \thanks{Linhui Xiao is with the Peng Cheng Laboratory (PCL), Shenzhen 518066, China.}%
}

\markboth{}{}
\maketitle

\begin{abstract}
\input{section/0_abstract}
\end{abstract}


\input{section/1_introduction}
\input{section/2_related_work}
\input{section/3_methodology}
\input{section/4_experiments}

\bibliographystyle{IEEEtran}
\bibliography{main}

\end{document}

%% file: section/0_abstract.tex
Visual grounding (VG) localizes objects from natural-language queries through context-dependent localization rather than simple recognition, yet it typically suffers substantial performance degradation under distribution shifts that alter not only appearance but also scene context and inter-object relations, where standard test-time adaptation (TTA) methods perform poorly. In this work, we formalize this issue as a new setting, Test-time Adapted Grounding, where a pre-trained VG model adapts using only unlabeled test inputs, and we propose a new method, Grounding-TTA, to explicitly adapt context-dependent localization beyond appearance-level statistics. Grounding-TTA performs symmetric bi-contextual self-consistency via two complementary adaptation directions: Context-to-Instance (C2I), which infers the target instance from the surrounding context, and Instance-to-Context (I2C), which preserves target evidence under potentially shifted contextual cues. We adapt these two directions using a Hierarchical Intra-token Masking strategy to enforce multi-level semantic consistency. Furthermore, to address the absence of classification confidence in regression-based grounding, we introduce an Internal-state-driven Adaptive Weighting mechanism that quantifies sample uncertainty from localization representation divergence across stochastic passes and softly modulates the two synergistic branches per sample. Across ten cross-dataset benchmarks, seven corruption types, and three grounding backbones, Grounding-TTA consistently improves robustness over strong TTA baselines. These results indicate that effective VG adaptation should target context-dependent localization rather than mere appearance shifts. Our code is available at \url{https://github.com/yangxianbin666/Grounding-TTA}.

%% file: section/1_introduction.tex
\section{Introduction}
\label{sec:intro}

\IEEEPARstart{V}{isual} perception is shifting toward increasingly open-ended scenarios by integrating with language. Visual grounding (VG)~\cite{vg_survey,transvg}, also known as referring expression comprehension, is a representative instance-level task at such an intersection, which localizes target objects from complex scenes using unconstrained natural language descriptions.
Although the open-ended setting endows visual grounding models with decent generalization to novel objects, modern approaches nevertheless exhibit an excessive reliance on specific training data.
For example, CLIP-VG~\cite{clipvg} trained on RefCOCO~\cite{coco} achieves 84.29\% accuracy on the validation set, while its performance drops to only 28.22\% when directly transferred to ReferIt~\cite{referit}.
This deficiency in robustness restricts the deployment of visual grounding in real applications such as vision-language navigation~\cite{anderson2018vision} and human-robot interaction~\cite{das2017visual}.

Several works address grounding robustness from the training perspective~\cite{GLIP,grounding-dino,mdetr,ofa}. 
For instance, the GLIP family~\cite{GLIP} improves open-world grounding through large-scale pretraining on diverse data. 
While effective, such approaches are often computationally expensive: GLIP-Large is trained on over 30 million samples using 64 V100 GPUs, a cost that is prohibitive for most research labs. 
This motivates a practical direction to seek lightweight adaptation for visual grounding that improves robustness without incurring high costs.

Motivated by this, we investigate robustness from the testing perspective rather than further scaling training data and model size.
Test-time adaptation (TTA)~\cite{Tent,yuan2023robust,gong2023sotta,TTA_survey} has recently emerged as a promising direction to enhance model robustness without using extra training data.
By adapting models to unlabeled test inputs, TTA eliminates the need for costly retraining or annotations, making it a cost-effective approach for improving generalization.
However, despite its success in classification or detection, TTA has not yet been explored for visual grounding due to its complex open-ended nature.
In this work, we fill this gap by introducing a new setting, test-time adapted grounding, which aims to improve the robustness of visual grounding by performing adaptation under diverse test-time scenarios.

Visual grounding and TTA appear to be a natural fit, but their integration is far from straightforward.
Unlike the image classification or object detection tasks typically considered in traditional TTA~\cite{Tent,vs2023towards,TTA_survey}, VG requires locating a target object in complex, multi-object scenes conditioned on open-ended language queries.
This makes VG much closer to a multimodal reasoning problem, where the model must comprehensively exploit rich contextual signals, such as diverse object and scene attributes, as well as heterogeneous relations among multiple entities.
In such a setting, the performance of a source grounding model can degrade at test time not only due to visual appearance shifts or the presence of unseen object categories, but also because of unfamiliar scene layouts and contextual configurations. For example, a test image may contain the same object class \texttt{dog} as in training, where dogs consistently co-occur with \texttt{sofas} and \texttt{cushions}, yet at test time the dog may instead appear behind \texttt{potted plants} or next to \texttt{flowerpots}, making context-dependent localization more challenging.

This comparison highlights that the open-ended, multi-object nature of visual grounding makes TTA for grounding substantially more challenging. Naively transplanting traditional TTA strategies leads to a fundamental mismatch: adaptation largely targets low-level appearance statistics or classification-style entropy, while the context-dependent multimodal alignment required for disambiguating target referents remains under-adapted, resulting in limited or unstable gains. Therefore, it is necessary to move beyond appearance-level shifts as in conventional TTA and to explicitly adapt context-dependent localization at test time.

To address these challenges, we propose Grounding-TTA, a test-time adaptation method for visual grounding that adapts context-dependent localization rather than merely low-level appearance statistics. 
Our core design constructs two complementary adaptation branches from a single unlabeled test sample: (i) Context-to-Instance adaptation (C2I) perturbs high-attention instance-focused tokens and encourages the model to infer target evidence from the surrounding multimodal context. Conversely, (ii) Instance-to-Context adaptation (I2C) perturbs lower-attention contextual tokens and encourages the model to preserve target evidence under potentially shifted contextual cues. 
Formally, we refer to this approach as \textbf{Bi-Contextual Self-Consistency Learning}, where symmetric self-consistency between the unmasked and complementary masked views calibrates bidirectional instance--context interactions in the target domain. We further enhance multi-level semantic learning in self-consistency by proposing a \textbf{Hierarchical Intra-token Masking} strategy.

Another core component of Grounding-TTA is \textbf{Internal-State-Driven Adaptive Weighting}. Although C2I and I2C act synergistically, they impose asymmetric perturbation strengths: I2C perturbs the broad set of contextual tokens and thus provides stronger context-invariance regularization than C2I. Assigning fixed equal weights across all test instances is therefore suboptimal. On easy, confident samples, moderating this stronger contextual perturbation (I2C) preserves accurate source localization and avoids over-adaptation; on harder, uncertain samples under severe contextual shift, smoothly increasing the weight of I2C around equal balance retains bi-contextual synergy while enforcing stronger context-invariance regularization against shifted background cues.
However, regression-based visual grounding models predict continuous box coordinates without classification logits for confidence estimation. We address this by quantifying sample uncertainty via the covariance divergence of internal localization representations across stochastic forward passes, which tracks grounding difficulty and drives sample-wise adaptive weighting between the two branches.

In summary, the main contributions of this work are as follows:
\begin{itemize}
\item This work introduces Test-time Adapted Grounding to explore test-time adaptation for visual grounding, with a corresponding solution: Grounding-TTA via adaptive bi-contextual self-consistency learning. Our work aims to adapt context-dependent localization rather than merely low-level appearance statistics.
\item We propose three synergistic components: \textbf{(i)} Bi-contextual self-consistency learning that decouples context-dependent localization into complementary branches; \textbf{(ii)} Hierarchical intra-token masking that enforces multi-level semantic consistency; and \textbf{(iii)} Internal-state-driven adaptive weighting that dynamically balances the two branches, maintaining the stability of the adaptation process.
\item We conduct comprehensive experiments on ten cross-dataset benchmarks, consistently surpassing existing TTA methods. Further evaluations on cross-corruption settings and multiple grounding backbones validate the effectiveness and adaptability of our approach.
\end{itemize}

%% file: section/2_related_work.tex
\section{Related Work}
\label{sec:related_work}
\noindent{\textbf{Visual Grounding}} aims to ground the referent described by a natural language expression in an image. Early visual grounding methods evolved from two-stage pipelines that generate and rank object proposals~\cite{two_stage_vg_refnms, two_stage_vg_modeling, zhang2018grounding, hong2019learning, liu2019improving, yang2019dynamic} into one-stage methods that directly predict bounding boxes without proposal generation~\cite{luo2020multi, yang2020improving}. Recently, transformer-based methods~\cite{transvg,clipvg, transvg++, liu2023dq, shi2023dynamic, su2024scanformer, xiao2024oneref, dai2025propvg} have been introduced, leveraging self-attention mechanisms to model complex interactions between visual and linguistic modalities. However, their generalization performance degrades significantly when encountering out-of-distribution data. To bridge this gap, several large-scale pre-training approaches such as Grounding DINO~\cite{grounding-dino} and GLIP~\cite{GLIP} have been proposed. These methods scale up model capacity and use mixed open-set data to enhance generalization. Another line of work focuses on introducing external knowledge through pre-trained vision-language models~\cite{adapting-clip, reclip}. ReCLIP~\cite{reclip} explores zero-shot transfer by leveraging CLIP for region-text matching and rule-based spatial reasoning. 
More recently, multimodal large language models (MLLMs) have been incorporated into grounding pipelines to inject stronger semantic priors and enhance open-world generalization~\cite{chen2025leveraging, peng2023kosmos, han2024zero}. 
These models offer promising reasoning and transfer ability, but they also typically come with substantially larger model capacity, higher inference cost, and more complex deployment requirements. Specialized visual grounding models remain competitive as recent results suggest that lightweight specialized models can outperform MLLMs on standard grounding benchmarks, while being far more efficient in parameter scale and deployment cost~\cite{xiao2024oneref,dai2025propvg}. This motivates us to focus on specialized grounding models and study how to improve their out-of-distribution robustness at test time without extra annotations or costly retraining.

\noindent{\textbf{Test-Time Adaptation}} adapts pre-trained models to new target domains without access to source data or target labels. The first work, Tent~\cite{Tent} proposes to adapt model parameters by minimizing the classification entropy of test samples. Following this, many works have adopted similar objectives for updating small parts of the model, with improvements in efficiency and stability~\cite{EATA, mirza2022norm, gong2022note, yuan2023robust, niloy2024effective, zhaodelta, gong2023sotta, song2023ecotta, FATA, dongtowards, DEYO}. For instance, EATA~\cite{EATA} introduces an entropy-based sample selection strategy to filter out unreliable samples during adaptation. SAR~\cite{SAR} further enhances this by combining reliable sample selection with sharpness-aware optimization to prevent model collapse under wild test scenarios. DeYO~\cite{DEYO} incorporates object-destroying transformations to filter predictions driven by non-structural cues. Recently, vision-language TTA methods have also been developed for CLIP-style models, including distributional Gaussian estimation in DOTA~\cite{DOTA}, bilateral information-aware adaptation in BITTA~\cite{BITTA}, dynamic logit adjustment in DLAE~\cite{DLAE}, and prototype-based adaptation in PTA~\cite{PTA}. Although effective for zero-shot classification, these approaches assume a fixed discrete category vocabulary, class-conditional prototypes, or explicit classification logits, which cannot be directly applied to open-ended referring expressions and continuous box regression in visual grounding.

Despite these TTA methods being developed for general image classification tasks, TTA has also been extended to other vision tasks like semantic segmentation~\cite{hybrid_tta, lee2024becotta, ni2024distribution, kundu2021generalize} and object detection~\cite{liu2024mlfa, vs2023towards, li2022source, MOS}. These methods focus on self-training with pseudo-labels. DAT~\cite{ni2024distribution} employs a teacher--student framework with uncertainty-guided pseudo-labeling for semantic segmentation. MOS~\cite{MOS} proposes a model synergy strategy that dynamically assembles historical checkpoints to generate stable pseudo-labels for 3D detectors at test time. Following this line, READ~\cite{READ} mitigates multimodal reliability bias by adapting cross-modal self-attention layers, CASP~\cite{CASP} extends TTA to multimodal sentiment analysis by leveraging contrastive learning-based adaptation and stable pseudo-label generation, SSA~\cite{SSA} addresses continuous regression TTA by aligning target features within a regression-significant source PCA subspace, and PEA~\cite{PEA} performs backprop-free embedding alignment by progressively correcting layer-wise mean, variance, and covariance shifts. However, existing distribution-alignment and regression TTA methods largely match global feature statistics rather than calibrating the bidirectional instance--context interactions essential for localizing referred targets in complex scenes, leaving the applicability of TTA methods to visual grounding largely unexplored.

%% file: section/3_methodology.tex
\section{Methodology}
In this section, we first define the task setting of test-time adapted grounding. We then present the overall framework of Grounding-TTA, followed by its three key components: symmetric bi-contextual self-consistency learning, hierarchical intra-token masking, and internal-state-driven adaptive weighting.

\subsection{Task Formulation}
\label{sec:preliminary}
\noindent \textbf{Test-time adapted grounding.}
We study visual grounding under test-time distribution shifts. In this setting, a model is first trained on a labeled source dataset $\mathcal{D}_S = \{(\mathbf{I}^{(n)}_s, \mathbf{q}^{(n)}_s, \mathbf{b}^{(n)}_s)\}_{n=1}^{N_s}$ where each sample consists of an image $\mathbf{I} \in \mathbb{R}^{H_{\text{img}}\times W_{\text{img}}\times3}$, a referring expression $\mathbf{q}$, and the corresponding ground-truth bounding box $\mathbf{b} \in \mathbb{R}^4$. At test time, the model encounters an unlabeled target dataset $\mathcal{D}_T = \{(\mathbf{I}^{(n)}_t, \mathbf{q}^{(n)}_t)\}_{n=1}^{N_t}$ under distribution shifts, where $N_s$ and $N_t$ denote the number of source and target samples, respectively. Adaptation uses only the unlabeled target samples.

\noindent \textbf{Visual grounding formulation.}
We consider a class of visual grounding models that predict the target bounding box from joint visual-language representations. Given an image $\mathbf{I}$ and a referring expression $\mathbf{q}$, the model first produces a multimodal token sequence $\mathcal{H}=\{\mathbf{h}_n\}_{n=1}^{N}$, where $N=N_v+N_l$ is the total number of visual and language tokens and each token $\mathbf{h}_n \in \mathbb{R}^d$. Based on these tokens, a multimodal interaction module $\Phi$ aggregates target-relevant cross-modal evidence to derive a localization representation $\mathbf{o}_{\text{loc}} = \Phi(\mathcal{H}) \in \mathbb{R}^d$, and predicts the bounding box through a task head $\psi$:
\begin{equation}
    \hat{\mathbf{b}} = \psi(\mathbf{o}_{\text{loc}}),
\end{equation}
where $\hat{\mathbf{b}} \in \mathbb{R}^4$ denotes the predicted bounding box. Source training minimizes the loss between $\hat{\mathbf{b}}$ and the ground-truth box $\mathbf{b}$.

\subsection{Overview}
\begin{figure*}
    \centering
    \includegraphics[width=1.0\linewidth]{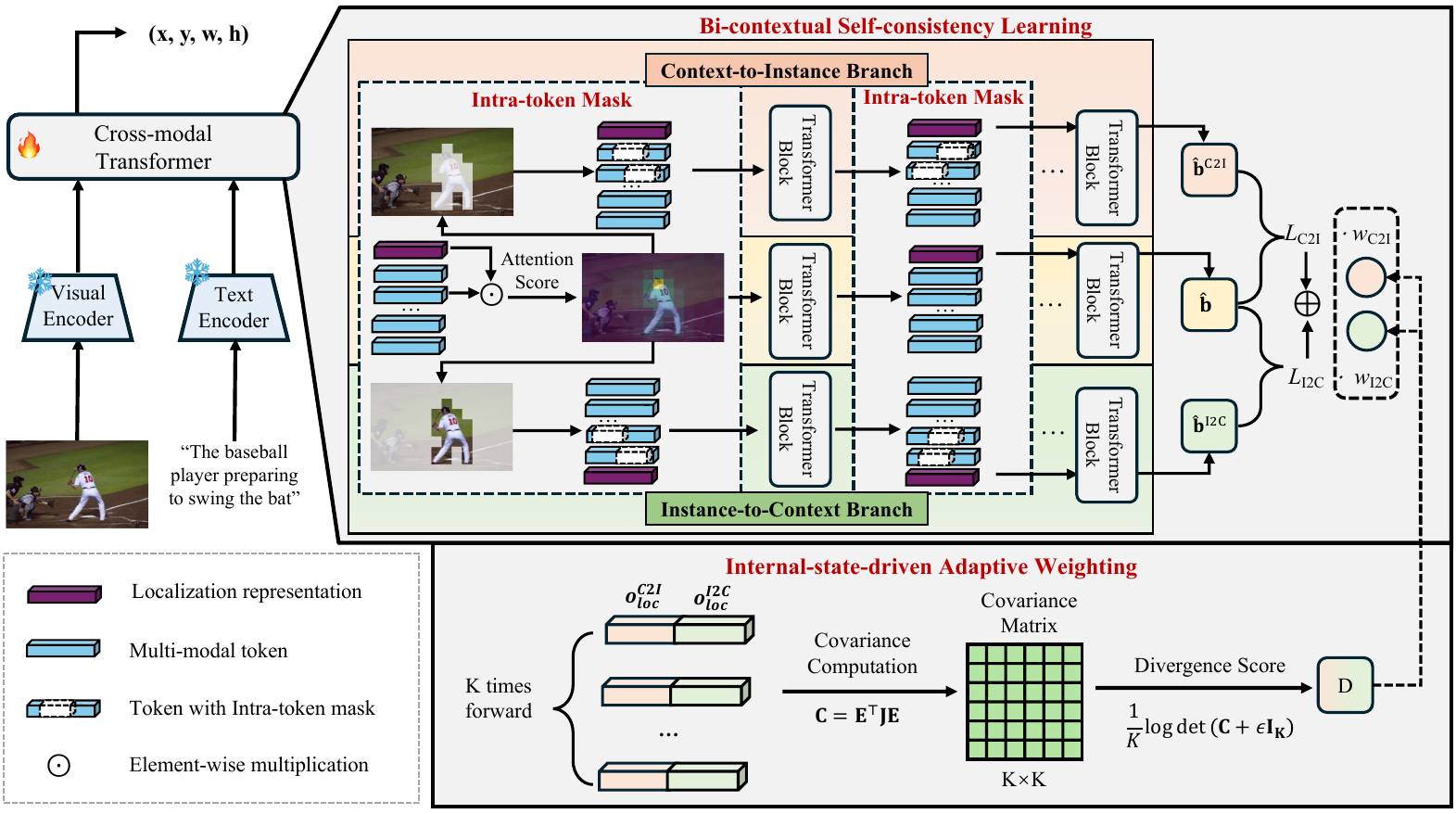}
    \vspace{-10pt}
    \caption{\textbf{Overview of Grounding-TTA.} The framework employs dual masking branches (context-to-instance and instance-to-context) operating at hierarchical feature levels to enforce multi-level self-consistency. Branch weights are softly modulated per sample using internal-state uncertainty derived from localization representation divergence across stochastic forward passes.}
    \label{fig:framework}
    \vspace{-5pt}
\end{figure*}

As illustrated in Fig.~\ref{fig:framework}, Grounding-TTA constructs two complementary branches for each unlabeled test sample: context-to-instance (C2I) and instance-to-context (I2C). The former encourages the model to recover target evidence from surrounding context, while the latter preserves target evidence and reduces over-reliance on potentially shifted contextual cues. 

To make these two adaptation signals effective, we first construct complementary masked views through hierarchical intra-token masking, so that the model is perturbed from different semantic perspectives while maintaining the original localization target. We then enforce symmetric self-consistency between the original and perturbed views at the feature, attention, and output levels. Finally, since the optimal balance between the two branches varies with sample uncertainty, we dynamically combine them using an internal-state-driven adaptive weighting strategy based on the model's dispersion across stochastic forward passes.

\subsection{Bi-Contextual Self-Consistency Learning}
\label{sec:synergistic}
We first describe how the two complementary branches are constructed and optimized from a single unlabeled test sample. At a given interaction layer of $\Phi$, the localization token aggregates target-relevant multimodal cues through multi-head attention. Its head-averaged attention weights over all $N$ multimodal tokens provide a direct estimate of token relevance:
\begin{equation}
\mathbf{s} = \frac{1}{H}\sum_{h=1}^{H}\mathrm{softmax}\!\left( \frac{\mathbf{q}_{\text{loc}}^{(h)} {\mathbf{K}^{(h)}}^\top}{\sqrt{d_k}} \right) \in \mathbb{R}^N,
\label{eqn:attn_score}
\end{equation}
where $\mathbf{q}_{\text{loc}}^{(h)} \in \mathbb{R}^{d_k}$ is the query vector of the localization token for head $h$, $\mathbf{K}^{(h)} \in \mathbb{R}^{N \times d_k}$ is the key matrix of the $N$ multimodal tokens, and $d_k = d/H$ is the per-head dimension across $H$ attention heads.

Using these layer-wise attention scores, we generate two complementary masked views through hierarchical intra-token masking (detailed in Sec.~\ref{sec:mask}), where the C2I and I2C branches differ solely in which token subset is perturbed. \textit{For brevity, we present the adaptation objective using the C2I branch as an example, and the I2C branch follows an identical formulation with its complementary masked token set.}
Both the unmasked input and the masked views are processed by the shared module $\Phi$ and regression head $\psi$ to yield the clean localization representation $\mathbf{o}_{\text{loc}}$ and box $\hat{\mathbf{b}}$, together with the branch-specific representation $\mathbf{o}_{\text{loc}}^{\text{C2I}}$ and predicted box $\hat{\mathbf{b}}^{\text{C2I}}$.

To ensure robust adaptation, the objective enforces symmetric self-consistency between the original forward pass and the masked branch across three levels, corresponding to different stages of the visual grounding pipeline, allowing gradients to propagate jointly through both views:

\noindent\textbf{Feature-level consistency} aligns the high-level localization representations via cosine distance so that target semantics remain invariant under complementary perturbation:
\begin{equation}
    \mathcal{L}_{\text{C2I}}^{feat} = 1 - \frac{\mathbf{o}_{\text{loc}}^\top \mathbf{o}_{\text{loc}}^{\text{C2I}}}{\|\mathbf{o}_{\text{loc}}\|_2 \,\|\mathbf{o}_{\text{loc}}^{\text{C2I}}\|_2}.
\end{equation}

\noindent\textbf{Attention-level consistency} aligns the localization attention distribution across views, discouraging erratic attention drift under domain shift:
\begin{equation}
    \mathcal{L}_{\text{C2I}}^{att} = \mathrm{KL}\!\big(\mathbf{s}\,\|\,\mathbf{s}^{\text{C2I}}\big),
\end{equation}
where $\mathbf{s}$ and $\mathbf{s}^{\text{C2I}}$ denote the final-layer localization attention distributions from the unmasked and C2I branches, respectively.

\noindent\textbf{Output-level consistency} enforces geometric agreement between the predicted bounding boxes of the unmasked and perturbed views:
\begin{equation}
    \mathcal{L}_{\text{C2I}}^{out} = \lambda_{\text{reg}}\,\mathrm{MSE}\!\big(\hat{\mathbf{b}},\hat{\mathbf{b}}^{\text{C2I}}\big) + \mathcal{L}_{\text{IoU}}\!\big(\hat{\mathbf{b}},\hat{\mathbf{b}}^{\text{C2I}}\big),
\end{equation}
where $\mathrm{MSE}(\cdot,\cdot)$ and $\mathcal{L}_{\text{IoU}}(\cdot,\cdot)$ denote mean squared coordinate error and IoU loss, respectively, with $\lambda_{\text{reg}}=2$.
Coupling consistency across feature, attention, and output spaces promotes coherent localization behavior across intermediate stages and mitigates representation drift during adaptation.

The branch loss for C2I is a weighted combination of these three components:
\begin{equation}
    \mathcal{L}_{\text{C2I}} = \lambda_f\mathcal{L}_{\text{C2I}}^{feat} + \lambda_a\mathcal{L}_{\text{C2I}}^{att} + \lambda_o\mathcal{L}_{\text{C2I}}^{out},
\end{equation}
where $\lambda_f, \lambda_a, \lambda_o$ balance the contribution of each component, set to 1, 0.5, 1, respectively. The I2C branch loss $\mathcal{L}_{\text{I2C}}$ is computed identically with its corresponding masked outputs. These two branch losses are then adaptively combined using the internal-state-driven weighting mechanism described in Sec.~\ref{sec:adaptive_weight}.

\subsection{Hierarchical Intra-Token Masking}
\label{sec:mask}
We next describe how the two complementary perturbed views are constructed. The key is to separate instance-dominant and context-dominant evidence from a single test sample. Using the attention scores defined in Eq.~\eqref{eqn:attn_score}, we partition the multimodal tokens into two subsets:
\begin{equation}
\mathcal{H}_{\text{C2I}} = \{\mathbf{h}_i \mid s_i > \tau \}, \quad \mathcal{H}_{\text{I2C}} = \{\mathbf{h}_i \mid s_i \leq \tau \},
\label{eqn:partition}
\end{equation}
where $\tau$ is a predefined threshold set to $0.01$. This attention-based partition serves as a practical proxy: tokens in $\mathcal{H}_{\text{C2I}}$ predominantly concentrate on the target instance and its primary localization cues, whereas tokens in $\mathcal{H}_{\text{I2C}}$ mainly capture the broader surrounding scene and auxiliary context (we quantitatively analyze this spatial alignment and threshold sensitivity in Sec.~\ref{sec:mechanism}). Because $\mathcal{H}$ includes both visual and linguistic tokens, the partition operates jointly across modalities while preserving cross-modal relational structure during adaptation.

Unlike conventional masking that drops entire tokens, we perform \textit{intra-token} feature-dimension perturbation so that partial semantic cues remain intact. For each selected token $\mathbf{h}_i$, we apply:
\begin{equation}
    \mathrm{Mask}(\mathbf{h}_i) = \mathbf{h}_i \odot \mathbf{m}_i + \bm{\eta}_i \odot (\mathbf{1} - \mathbf{m}_i),
\end{equation}
where $\odot$ denotes element-wise multiplication, $\mathbf{m}_i = [m_i^{(1)}, \dots, m_i^{(d)}]^\top \in \{0,1\}^d$ is a binary mask with $m_i^{(j)} \sim \mathrm{Bernoulli}(1 - r)$, and $\bm{\eta}_i \sim \mathcal{N}(\mathbf{0}, \sigma^2\mathbf{I}_d)$ ($\sigma=0.01$) is low-variance Gaussian perturbation replacing masked channels with probability $r \in [0, 1]$ (default $r=0.65$). At a masked interaction layer, the C2I branch perturbs only the high-attention subset $\mathcal{H}_{\text{C2I}}$:
\begin{equation}
    \hat{\mathcal{H}}_{\text{C2I}} = \{\mathrm{Mask}(\mathbf{h}_i) \mid \mathbf{h}_i \in \mathcal{H}_{\text{C2I}}\} \cup \mathcal{H}_{\text{I2C}},
\end{equation}
while the complementary I2C branch perturbs only the lower-attention contextual subset $\mathcal{H}_{\text{I2C}}$:
\begin{equation}
    \hat{\mathcal{H}}_{\text{I2C}} = \mathcal{H}_{\text{C2I}} \cup \{\mathrm{Mask}(\mathbf{h}_i) \mid \mathbf{h}_i \in \mathcal{H}_{\text{I2C}}\}.
\end{equation}

Critically, instead of applying masking only at the input layer, we apply this intra-token masking hierarchically across multiple selected layers $\mathcal{L} \subset \{1, \dots, L\}$ of the multimodal interaction module $\Phi$ (defaulting to layers 2--5 in 6-layer backbones). At each layer $\ell \in \mathcal{L}$, we recompute the attention scores $\mathbf{s}^{(\ell)}$ according to Eq.~\eqref{eqn:attn_score} and re-partition the tokens accordingly before applying the masking operation. This hierarchical design serves two purposes. First, it creates a cascade of progressively refined perturbations, forcing the model to develop robust representations at multiple semantic levels, from low-level features to high-level abstractions. Second, it prevents the model from trivially memorizing a fixed masking pattern, as the masked token sets evolve dynamically across layers based on the learned attention distributions.

\subsection{Internal-State-Driven Adaptive Weighting}
\label{sec:adaptive_weight}
Although C2I and I2C act synergistically, they impose asymmetric perturbation strengths: I2C perturbs the broad contextual subset $\mathcal{H}_{\text{I2C}}$ and thus acts as a stronger context-invariance regularizer than C2I. Assigning fixed equal weights overlooks variations in sample difficulty and contextual shift across test inputs. When a sample exhibits high uncertainty under severe contextual shift, moderately increasing $w_{\text{I2C}}$ around equal balance retains bi-contextual synergy while enforcing stronger context-invariance regularization and adaptation strength; conversely, on confident samples, reducing $w_{\text{I2C}}$ moderates contextual perturbation to preserve accurate source predictions and avoid over-adaptation. However, because regression-based visual grounding predicts continuous box coordinates without class probability distributions, standard classification entropy cannot directly estimate sample uncertainty.

To address this, we propose a dynamic weighting strategy that adaptively balances the two branches based on the model's internal state. Our key insight is that the dispersion of the model's internal localization representations across stochastic forward passes provides a reliable, label-free proxy for grounding difficulty. As introduced in Sec.~\ref{sec:preliminary}, the localization representation summarizes the visual and linguistic evidence used for bounding box regression, providing a compact semantic space to capture internal uncertainty. Following covariance-based uncertainty estimation~\cite{inside}, we measure the dispersion of the joint branch localization representations across stochastic forward passes. Specifically, we perform $K$ stochastic forward passes ($K=10$ by default) under stochastic intra-token perturbation. For the $k$-th pass ($k = 1, \dots, K$), we obtain branch localization representations $\mathbf{o}_{\text{loc}}^{\text{C2I},(k)}, \mathbf{o}_{\text{loc}}^{\text{I2C},(k)} \in \mathbb{R}^d$, concatenate them along the feature dimension into $\mathbf{e}^{(k)} \in \mathbb{R}^{2d}$, and stack these vectors as columns to form $\mathbf{E} = [\mathbf{e}^{(1)}, \dots, \mathbf{e}^{(K)}] \in \mathbb{R}^{2d \times K}$. To quantify dispersion across stochastic passes, we compute the centered $K \times K$ covariance matrix:
\begin{equation}
\mathbf{C} = \frac{1}{2d-1}\mathbf{E}^\top \mathbf{J} \mathbf{E},
\end{equation}
where $\mathbf{J} = \mathbf{I}_{2d} - \frac{1}{2d}\mathbf{1}_{2d}\mathbf{1}_{2d}^\top$ is the centering matrix. The divergence score is then defined as the log-determinant of the regularized covariance matrix:
\begin{equation}
D = \frac{1}{K}\log\det\!\big(\mathbf{C} + \epsilon\,\mathbf{I}_K\big),
\end{equation}
where a small regularization term $\epsilon\,\mathbf{I}_K$ ensures numerical stability. This score reflects the representation volume spanned by the $K$ stochastic passes; a larger volume indicates greater dispersion and thus higher uncertainty. Finally, the adaptive weights are computed as:
\begin{equation}
\begin{gathered}
w_{\text{I2C}} = \mathrm{clip}\!\big(0.5 + (D - \gamma),\, 0,\, 1\big), \\
w_{\text{C2I}} = 1 - w_{\text{I2C}},
\end{gathered}
\label{eqn:adaptive_weights}
\end{equation}
where $\gamma$ tracks the exponential moving average of $D$. The final adaptation loss is:
\begin{equation}
    \mathcal{L} = w_{\text{C2I}}\mathcal{L}_{\text{C2I}} + w_{\text{I2C}}\mathcal{L}_{\text{I2C}}.
\end{equation}
Because $\mathcal{H}_{\text{I2C}}$ covers the broad contextual token set and naturally induces a larger consistency loss than $\mathcal{H}_{\text{C2I}}$ ($\mathcal{L}_{\text{I2C}} > \mathcal{L}_{\text{C2I}}$), rewriting the loss as $\mathcal{L} = \mathcal{L}_{\text{C2I}} + w_{\text{I2C}}(\mathcal{L}_{\text{I2C}} - \mathcal{L}_{\text{C2I}})$ shows that modulating $w_{\text{I2C}}$ around equal balance retains C2I synergy while scaling up context-invariance regularization and effective update magnitude on high-divergence samples, and scaling down joint perturbation on low-divergence samples to prevent over-adaptation.

%% file: section/4_experiments.tex
\section{Experiments}
\label{sec:experiments}
\subsection{Experimental Setup}
\label{sec:setup}
\noindent\textbf{Datasets and Evaluation Protocol.} We perform our experiments on five widely used visual grounding datasets: RefCOCO/+/g~\cite{coco,cocog}, ReferItGame~\cite{referit}, and Flickr30K Entities~\cite{flickr}. To benchmark test-time adaptation under distribution shift, we construct ten cross-dataset transfer settings (23 evaluation splits in total), including RefCOCO$\rightarrow$ReferIt. We further evaluate robustness under hybrid appearance and domain shifts by applying seven common visual corruptions at severity level 3 to target-domain images (RefCOCO$\rightarrow$ReferIt-C). For brevity, we denote RefCOCO, RefCOCO+, RefCOCOg, ReferItGame, and Flickr30K Entities by C, C+, C-g, R, and F, respectively. Grounding-TTA updates the model online in one pass over each unlabeled target split, without access to source data. We then evaluate the adapted model on that split using Acc@0.5 (\%).

\begin{table*}[t]
\footnotesize
\centering
\setlength{\tabcolsep}{1.6pt}
\renewcommand{\arraystretch}{1.08}
\caption{Cross-dataset transfer results across ten benchmarks (23 splits) comparing visual grounding methods and test-time adaptation approaches. Methods marked with $^\dagger$ are adapted to visual grounding for task compatibility. Bold indicates best performance, underline indicates second best.}
\label{tab:cross_dataset_transfer}
\resizebox{\textwidth}{!}{
\begin{tabular}{l|cc|cc|ccc|cc|cc|cc|cc|cc|ccc|ccc|c}
\hline
\multirow{2}{*}{Method} & \multicolumn{2}{c|}{C$\rightarrow$R} & \multicolumn{2}{c|}{C$\rightarrow$F} & \multicolumn{3}{c|}{R$\rightarrow$C} & \multicolumn{2}{c|}{R$\rightarrow$F} & \multicolumn{2}{c|}{C+$\rightarrow$R} & \multicolumn{2}{c|}{C+$\rightarrow$F} & \multicolumn{2}{c|}{C-g$\rightarrow$R} & \multicolumn{2}{c|}{C-g$\rightarrow$F} & \multicolumn{3}{c|}{R$\rightarrow$C+} & \multicolumn{3}{c|}{R$\rightarrow$C-g} & \multirow{2}{*}{Avg.} \\
\cline{2-24}
 & val & test & val & test & val & testA & testB & val & test & val & test & val & test & val & test & val & test & val & testA & testB & val-g & val-u & test-u & \\
\hline
\rowcolor{gray!20}
\multicolumn{25}{c}{\textbf{Visual Grounding Methods}} \\
\hline
VLTVG & 25.38 & 24.31 & 38.76 & 40.54 & 64.54 & 65.83 & \textbf{61.98} & 51.40 & 53.13 & 23.06 & 22.47 & 37.77 & 39.69 & 22.42 & 21.72 & 38.53 & 39.93 & 41.04 & 43.70 & \textbf{38.33} & 47.11 & 46.36 & 48.11 & 40.70 \\
TransCP & 29.01 & 27.71 & 38.35 & 40.62 & 64.26 & 65.55 & \underline{61.71} & 52.92 & 55.07 & 23.64 & 22.53 & 38.48 & 40.42 & 23.76 & 22.81 & 40.34 & 42.23 & 40.17 & 42.70 & 36.90 & 47.40 & 46.73 & 46.90 & 41.31 \\
ResVG & 25.77 & 26.58 & 37.62 & 39.54 & 64.02 & 65.58 & 59.99 & 52.67 & 54.71 & - & - & - & - & - & - & - & - & 39.67 & 41.21 & 37.03 & 46.92 & - & - & - \\
PAML & 29.07 & \underline{27.75} & \underline{41.70} & \underline{42.78} & \underline{65.04} & 67.16 & 60.10 & 53.33 & 55.63 & - & - & - & - & - & - & - & - & 44.03 & 47.43 & \underline{37.96} & 48.89 & - & - & - \\
\hline
\rowcolor{gray!20}
\multicolumn{25}{c}{\textbf{Test-Time Adaptation Methods}} \\
\hline
\rowcolor{gray!20}
No Adapt. & 28.22 & 26.61 & 40.59 & 41.68 & 64.87 & 71.01 & 57.23 & 56.21 & 57.79 & 24.20 & 22.51 & 38.87 & 40.47 & 28.00 & 26.09 & 43.49 & 44.78 & 46.87 & 54.20 & 36.64 & 48.52 & 47.91 & 48.15 & 43.26 \\
ST & 28.35 & 26.60 & 40.70 & 41.57 & 64.94 & 70.96 & 57.32 & 56.17 & 57.77 & 24.07 & 22.55 & 38.94 & 40.45 & 28.11 & 26.09 & 43.44 & 44.75 & 46.88 & 54.96 & 36.06 & 48.47 & 48.26 & 48.09 & 43.28 \\
ST-Norm & 28.19 & 26.63 & 40.60 & 41.67 & 64.85 & 71.03 & 57.26 & 56.18 & 57.80 & 24.22 & 22.51 & 38.85 & 40.44 & 27.99 & 26.10 & 43.49 & 44.78 & 46.85 & 54.80 & 36.69 & 48.54 & 47.98 & 48.17 & 43.29 \\
Tent\textsuperscript{†} & 26.79 & 25.13 & 34.89 & 35.74 & 64.21 & 70.20 & 56.87 & \underline{56.92} & 58.00 & \underline{27.17} & \underline{24.80} & 30.69 & 34.10 & \underline{28.89} & 27.73 & 44.67 & \underline{46.33} & 46.76 & 54.87 & 36.18 & 47.72 & 47.08 & 47.73 & 42.32 \\
CoTTA\textsuperscript{†} & 28.33 & 26.59 & 40.66 & 41.80 & 64.89 & 71.10 & 57.34 & 56.23 & 57.82 & 24.19 & 22.54 & 39.23 & 40.46 & 28.07 & 26.11 & 43.54 & 44.74 & 46.83 & 54.84 & 36.65 & 48.45 & 47.98 & \underline{48.23} & 43.33 \\
SAR\textsuperscript{†} & 28.18 & 25.75 & 40.59 & 41.68 & 65.03 & \underline{71.27} & 57.51 & 56.88 & \underline{58.03} & 24.75 & 22.55 & 39.19 & 39.12 & 25.98 & 22.15 & 43.59 & 44.89 & \underline{47.25} & \underline{55.20} & 36.65 & 48.94 & 48.45 & 48.22 & 43.12 \\
FOA\textsuperscript{†} & 28.86 & 27.36 & 40.57 & 41.32 & 64.89 & 71.01 & 57.28 & 56.17 & 57.54 & 24.01 & 22.31 & 38.91 & 40.49 & 28.52 & 26.73 & 43.67 & 44.89 & 46.89 & 54.82 & 36.63 & \underline{49.59} & \underline{49.20} & 48.16 & 43.47 \\
SSA & 28.35 & 27.04 & 40.50 & 41.41 & 64.26 & 70.66 & 57.04 & 55.68 & 57.30 & 23.98 & 22.03 & 38.73 & 40.14 & 28.19 & 26.67 & 43.60 & 44.88 & 46.43 & 54.47 & 36.53 & 48.39 & 47.79 & 47.90 & 43.13 \\
CASP\textsuperscript{†} & \underline{29.54} & 27.58 & 41.01 & 42.09 & 64.94 & 71.07 & 57.24 & 56.35 & 57.96 & 24.87 & 23.82 & \underline{39.95} & \underline{41.49} & 28.84 & \underline{27.91} & \underline{44.77} & 46.02 & 46.86 & 54.70 & 36.48 & 48.71 & 47.88 & 48.13 & \underline{43.84} \\
PEA & 28.18 & 26.68 & 40.27 & 41.39 & 63.73 & 69.90 & 56.43 & 54.79 & 56.39 & 24.07 & 22.50 & 38.76 & 40.31 & 27.87 & 26.11 & 43.46 & 44.69 & 45.99 & 53.95 & 35.63 & 47.89 & 47.39 & 47.50 & 42.78 \\
\rowcolor{blue!10}
\textbf{Ours} & \textbf{34.56} & \textbf{31.97} & \textbf{42.86} & \textbf{44.61} & \textbf{66.43} & \textbf{72.91} & 58.85 & \textbf{58.16} & \textbf{59.43} & \textbf{29.20} & \textbf{27.19} & \textbf{41.15} & \textbf{42.74} & \textbf{31.92} & \textbf{31.53} & \textbf{48.24} & \textbf{49.66} & \textbf{48.20} & \textbf{55.94} & 37.34 & \textbf{52.75} & \textbf{52.17} & \textbf{52.29} & \textbf{46.53} \\
\hline
\end{tabular}
}
\end{table*}

\begin{table*}[t]
\centering
\small
\setlength{\tabcolsep}{3pt}
\renewcommand{\arraystretch}{1.1}
\caption{Cross-corruption robustness results on RefCOCO$\rightarrow$ReferIt-C across seven corruption types at severity level 3 (Gaussian noise, Fog, Snow, Contrast, Shot noise, Pixelate, and Zoom blur). Both validation and test accuracy (Acc@0.5, \%) are reported.}
\label{tab:cross_corruption}
\begin{tabular}{l|cc|cc|cc|cc|cc|cc|cc|c}
\hline
\multirow{2}{*}{Method} & \multicolumn{2}{c|}{Gauss s3} & \multicolumn{2}{c|}{Fog s3} & \multicolumn{2}{c|}{Snow s3} & \multicolumn{2}{c|}{Contrast s3} & \multicolumn{2}{c|}{Shot Noise s3} & \multicolumn{2}{c|}{Pixelate s3} & \multicolumn{2}{c|}{Zoom Blur s3} & \multirow{2}{*}{Avg.} \\
\cline{2-15}
 & val & test & val & test & val & test & val & test & val & test & val & test & val & test & \\
\hline
\rowcolor{gray!20}
No Adapt. & 27.40 & 26.41 & 27.66 & 26.58 & 27.51 & 26.74 & 27.80 & 26.42 & 27.30 & 26.47 & 28.09 & 26.67 & 24.68 & 23.59 & 26.67 \\
ST & 27.59 & 26.40 & 28.00 & 26.58 & 27.73 & 26.76 & 27.95 & 26.46 & 27.27 & 26.49 & 28.41 & 26.66 & 24.65 & 23.56 & 26.75 \\
ST-Norm & 27.39 & 26.43 & 27.71 & 26.59 & 27.68 & 26.73 & 27.97 & 26.43 & 27.37 & 26.46 & 28.42 & 26.67 & 24.67 & 23.58 & 26.72 \\
Tent\textsuperscript{†} & 24.17 & 23.25 & 25.59 & 24.51 & 23.02 & 21.69 & 26.05 & 24.90 & 24.48 & 23.40 & 26.40 & 24.63 & 22.15 & 20.91 & 23.94 \\
CoTTA\textsuperscript{†} & 27.56 & 26.44 & 27.85 & 26.71 & 27.71 & 26.74 & 27.87 & 26.42 & 26.99 & 26.48 & 28.30 & 26.67 & 24.70 & 23.58 & 26.72 \\
SAR\textsuperscript{†} & 26.55 & 24.01 & 27.30 & 24.54 & 26.77 & 26.73 & 27.18 & 24.98 & 26.28 & 26.45 & 28.02 & 25.01 & 24.15 & 23.64 & 25.83 \\
FOA\textsuperscript{†} & 27.71 & 26.42 & 28.18 & 26.57 & 27.68 & 26.73 & 28.41 & 26.43 & 27.75 & 26.47 & 28.65 & 26.68 & 24.63 & 23.58 & 26.85 \\
SSA & 27.68 & \underline{26.79} & 27.87 & 26.81 & 27.88 & 26.86 & 28.07 & 26.75 & 27.29 & \underline{26.87} & 28.33 & 27.19 & 24.63 & 23.12 & 26.87 \\
CASP\textsuperscript{†} & \underline{27.95} & 26.77 & \underline{31.10} & \underline{28.24} & \underline{28.38} & \underline{28.23} & \underline{29.34} & \underline{27.67} & \underline{28.76} & 26.84 & \underline{30.74} & \underline{28.64} & \underline{25.01} & \underline{24.64} & \underline{28.02} \\
PEA & 27.56 & 26.42 & 27.71 & 26.51 & 27.66 & 26.67 & 28.11 & 26.39 & 27.17 & 26.50 & 28.33 & 26.66 & 24.46 & 23.49 & 26.69 \\
\rowcolor{blue!10}
\textbf{Ours} & \textbf{32.57} & \textbf{31.12} & \textbf{33.34} & \textbf{31.25} & \textbf{32.53} & \textbf{30.37} & \textbf{31.96} & \textbf{30.72} & \textbf{33.41} & \textbf{31.46} & \textbf{33.96} & \textbf{31.68} & \textbf{27.15} & \textbf{25.79} & \textbf{31.24} \\
\hline
\end{tabular}
\end{table*}

\noindent\textbf{Baseline Methods.} Since there is no prior work on TTA for visual grounding, we compare Grounding-TTA with cross-domain visual grounding models~\cite{VLTVG,resvg,transcp,PAML} and representative TTA baselines built on CLIP-VG~\cite{clipvg}: \textbf{(i) No Adapt.} directly evaluates the pre-trained source model without adaptation; \textbf{(ii) ST} and \textbf{(iii) ST-Norm} perform pseudo-label self-training over full parameters or normalization layers; \textbf{(iv) Tent\textsuperscript{†}}~\cite{Tent} minimizes spatial entropy over normalization layers; \textbf{(v) CoTTA\textsuperscript{†}}~\cite{cotta} applies mean-teacher consistency with IoU-based confidence estimation; \textbf{(vi) SAR\textsuperscript{†}}~\cite{SAR} combines reliable sample filtering with sharpness-aware minimization (SAM) and model recovery; \textbf{(vii) FOA\textsuperscript{†}}~\cite{foa} aligns localization features via test-time prompt optimization; \textbf{(viii) SSA}~\cite{SSA} aligns target features within a regression-significant source PCA subspace; \textbf{(ix) CASP\textsuperscript{†}}~\cite{CASP} performs multimodal regression TTA via modality-dropout contrastive learning and IoU-stable pseudo-labels; and \textbf{(x) PEA}~\cite{PEA} performs backprop-free progressive covariance alignment on localization embeddings. Implementation details of all baselines and additional comparisons (DeYO\textsuperscript{†}~\cite{DEYO} and READ\textsuperscript{†}~\cite{READ}) are provided in the supplementary material.

\subsection{Main Results}
\label{sec:main_results}
\noindent\textbf{Results on Cross-Dataset Shifts.} We conducted comprehensive experiments on ten cross-dataset adaptation benchmarks (23 evaluation splits in total) as reported in Table~\ref{tab:cross_dataset_transfer}. Compared with the strongest TTA baseline CASP\textsuperscript{†}~\cite{CASP}, Grounding-TTA consistently improves performance across all dataset pairs, achieving an average accuracy gain of +2.69\% across all 23 splits. Compared to No Adapt.\ (43.26\% average), our method achieves a substantial average improvement of +3.27\% (reaching 46.53\%), with notable gains of +6.34\% on RefCOCO$\rightarrow$ReferIt (val) and +5.36\% on RefCOCO$\rightarrow$ReferIt (test). Compared to open-vocabulary grounding methods TransCP~\cite{transcp} and PAML~\cite{PAML} that are specifically designed for cross-domain scenarios, our approach still demonstrates superior performance with +5.55\% improvement over TransCP~\cite{transcp} and +5.49\% over PAML~\cite{PAML} on RefCOCO$\rightarrow$ReferIt (val). This validates the effectiveness of our test-time adaptation strategy over methods that rely on enhanced training procedures.

\noindent\textbf{Results on Cross-Corruption Shifts.} To address hybrid shifts where cross-dataset discrepancies and data corruptions jointly occur, we further analyze the robustness of our method against severe corruption scenarios. We evaluate on the RefCOCO$\rightarrow$ReferIt-C transfer task, where seven types of corruptions at severity level 3 are applied: Gaussian noise, Fog, Snow, Contrast reduction, Shot noise, Pixelation, and Zoom blur. As shown in Table~\ref{tab:cross_corruption}, Grounding-TTA demonstrates superior and consistent performance across all corruption types. Specifically, our method achieves an average accuracy improvement of +4.57\% over the No Adapt.\ baseline (31.24\% vs.\ 26.67\%), with the most significant gains observed on Fog (+5.68\% on val, +4.67\% on test), Shot Noise (+6.11\% on val, +4.99\% on test), and Pixelate (+5.87\% on val, +5.01\% on test) corruptions. Compared to the second-best performing baseline CASP\textsuperscript{†}~\cite{CASP}, which is designed for multimodal regression tasks, Grounding-TTA outperforms it by an average of +3.22\% across all corruption types.

\begin{table}[t]
\centering
\small
\setlength{\tabcolsep}{4pt}
\renewcommand{\arraystretch}{1.1}
\caption{Ablation study on different masking strategies and adaptive reweighting.}
\label{tab:ablation_masking}
\begin{tabular}{ccc|cc|c}
\hline
\multirow{2}{*}{\makecell{I2C\\Mask}} & \multirow{2}{*}{\makecell{C2I\\Mask}} & \multirow{2}{*}{Adaptive} & \multicolumn{2}{c|}{C$\rightarrow$R} & \multirow{2}{*}{\makecell{R$\rightarrow$C-g\\val-g}} \\
\cline{4-6}
 & & & val & test & \\
\hline
\checkmark & \xmark & \xmark & 33.22 & 31.12 & 51.93 \\
\xmark & \checkmark & \xmark & 33.45 & 31.18 & 51.85 \\
\checkmark & \checkmark & \xmark & 33.62 & 31.21 & 52.21 \\
\rowcolor{blue!10}
\checkmark & \checkmark & \checkmark & \textbf{34.56} & \textbf{31.97} & \textbf{52.75} \\
\hline
\end{tabular}
\end{table}

\begin{table}[t]
\centering
\small
\setlength{\tabcolsep}{3pt}
\renewcommand{\arraystretch}{1.1}
\caption{Ablation study on different loss components. Feature loss operates on localization representations, attention loss on attention distributions, and output loss on bounding box predictions.}
\label{tab:ablation_loss}
\begin{tabular}{ccc|cc|c}
\hline
\multirow{2}{*}{\makecell{Feature\\Loss}} & \multirow{2}{*}{\makecell{Attention\\Loss}} & \multirow{2}{*}{\makecell{Output\\Loss}} & \multicolumn{2}{c|}{\makecell{C$\rightarrow$R}} & \multicolumn{1}{c}{\makecell{R$\rightarrow$C-g}} \\
\cline{4-6}
 & & & val & test & val-g \\
\hline
\checkmark & \xmark & \xmark & 33.13 & 31.88 & 52.29 \\
\xmark & \checkmark & \xmark & 30.21 & 28.55 & 48.92 \\
\xmark & \xmark & \checkmark & 33.17 & 31.14 & 52.44 \\
\xmark & \checkmark & \checkmark & 33.96 & 31.67 & 52.56 \\
\checkmark & \xmark & \checkmark & 33.19 & 31.42 & 52.51 \\
\checkmark & \checkmark & \xmark & 33.76 & 31.91 & 51.64 \\
\rowcolor{blue!10}
\checkmark & \checkmark & \checkmark & \textbf{34.56} & \textbf{31.97} & \textbf{52.75} \\
\hline
\end{tabular}
\end{table}

\begin{table}[t]
\centering
\small
\setlength{\tabcolsep}{3pt}
\renewcommand{\arraystretch}{1.1}
\caption{Analysis of masking strategies at different levels and modality scopes.}
\label{tab:ablation_mask_level}
\begin{tabular}{ll|cc|c}
\hline
\multirow{2}{*}{Mask Level} & \multirow{2}{*}{Mask Type} & \multicolumn{2}{c|}{C$\rightarrow$R} & \multirow{2}{*}{\makecell{R$\rightarrow$C-g\\val-g}} \\
\cline{3-5}
 & & val & test & \\
\hline
\multirow{3}{*}{Input Level} & Visual Mask & 32.21 & 30.38 & 52.18 \\
 & Text Mask & 31.36 & 29.33 & 51.43 \\
 & Multimodal Mask & 30.42 & 28.60 & 50.93 \\
\hline
\multirow{3}{*}{Feature Level} & Visual Mask & 33.82 & 31.25 & 52.09 \\
 & Text Mask & 31.44 & 30.11 & 52.11 \\
\rowcolor{blue!10}
 & Multimodal Mask & \textbf{34.56} & \textbf{31.97} & \textbf{52.75} \\
\hline
\end{tabular}
\end{table}

\subsection{Ablation Studies}
\label{sec:ablation}

\noindent{\textbf{Ablation Study.}} To validate the effectiveness of each component, we conduct ablation studies on RefCOCO$\rightarrow$ReferIt and ReferIt$\rightarrow$RefCOCOg and report the results of the main components in Table~\ref{tab:ablation_masking}. We observe that only using I2C mask or C2I mask leads to comparable performance (33.22\% vs.\ 33.45\% on val), while naively combining both masking strategies without adaptive weighting only brings marginal improvement (33.62\% on val). By integrating the adaptive weighting mechanism, our full model achieves the best performance of 34.56\% on val. The results of different combinations of the three loss components for each branch are reported in Table~\ref{tab:ablation_loss}. Note that feature loss and output loss individually achieve similar performance (33.13\% vs.\ 33.17\% on val), proving the effectiveness of these two losses. Attention loss alone performs worse (30.21\% on val) but still provides complementary information. Combining all three loss components yields the best performance (34.56\% on val).

\begin{table}[t]
\centering
\small
\setlength{\tabcolsep}{3pt}
\renewcommand{\arraystretch}{1.1}
\caption{Analysis of hierarchical masking across different interaction layers. L2--L6 denote layers 2 to 6 of the 6-layer multimodal interaction module.}
\label{tab:analysis_masking_layers}
\begin{tabular}{ccccc|cc|c}
\hline
\multicolumn{5}{c|}{Masking Layers} & \multicolumn{2}{c|}{C$\rightarrow$R} & \multirow{2}{*}{\makecell{R$\rightarrow$C-g\\val-g}} \\
\cline{1-8}
L2 & L3 & L4 & L5 & L6 & val & test & \\
\hline
\rowcolor{blue!10}
\checkmark & \checkmark & \checkmark & \checkmark & \xmark & \textbf{34.56} & \textbf{31.97} & 52.75 \\
\checkmark & \checkmark & \checkmark & \xmark & \xmark & 33.76 & 31.62 & 52.77 \\
\checkmark & \checkmark & \xmark & \xmark & \xmark & 33.60 & 31.90 & 52.55 \\
\checkmark & \checkmark & \checkmark & \checkmark & \checkmark & 31.55 & 29.58 & 52.34 \\
\checkmark & \xmark & \xmark & \xmark & \xmark & 31.26 & 29.74 & 51.81 \\
\xmark & \checkmark & \checkmark & \checkmark & \xmark & 33.67 & 31.73 & \textbf{53.02} \\
\xmark & \checkmark & \checkmark & \xmark & \xmark & 33.48 & 30.95 & 52.83 \\
\hline
\end{tabular}
\end{table}

\begin{table}[t]
\centering
\small
\setlength{\tabcolsep}{4pt}
\renewcommand{\arraystretch}{1.1}
\caption{Comparison of different adaptive weighting strategies.}
\label{tab:adaptive_strategy}
\begin{tabular}{l|cc|cc}
\hline
\multirow{2}{*}{Method} & \multicolumn{2}{c|}{C$\rightarrow$R} & \multicolumn{2}{c}{C+$\rightarrow$R} \\
\cline{2-5}
 & val & test & val & test \\
\hline
Layer-wise & 33.96 & 31.00 & 28.09 & 26.28 \\
Loss-based & 33.92 & 31.38 & 28.61 & 26.61 \\
Dropout-based & 33.81 & 30.88 & 28.00 & 26.10 \\
\rowcolor{blue!10}
\textbf{Ours (Divergence)} & \textbf{34.56} & \textbf{31.97} & \textbf{29.20} & \textbf{27.19} \\
\hline
\end{tabular}
\end{table}

\begin{table}[t]
\centering
\small
\setlength{\tabcolsep}{5pt}
\renewcommand{\arraystretch}{1.1}
\caption{Correlation between sample difficulty and internal-state divergence across five equal-size quantiles on RefCOCO$\rightarrow$ReferIt (val).}
\label{tab:difficulty}
\begin{tabular}{l|ccc}
\hline
Difficulty Bin & Div.\ Score ($\uparrow$) & IoU ($\downarrow$) & Acc (\%) ($\downarrow$) \\
\hline
Very Easy & $[-1.00,\,-0.75]$ & 0.505 & 55.26 \\
Easy      & $[-0.75,\,-0.67]$ & 0.376 & 34.73 \\
Medium    & $[-0.67,\,-0.61]$ & 0.311 & 25.34 \\
Hard      & $[-0.61,\,-0.54]$ & 0.233 & 16.61 \\
Very Hard & $[-0.54,\,-0.34]$ & 0.169 & 9.25 \\
\hline
\end{tabular}
\end{table}

\begin{table}[t]
\centering
\small
\setlength{\tabcolsep}{4pt}
\renewcommand{\arraystretch}{1.1}
\caption{Generality of Grounding-TTA across different visual grounding backbones under three cross-dataset transfer settings. We report Acc@0.5 (\%).}
\label{tab:backbone_generality}
\begin{tabular}{llccc}
\hline
Models & Settings & C$\rightarrow$R & C+$\rightarrow$R & C-g$\rightarrow$R \\
\hline
\multirow{2}{*}{CLIP-VG}
& w/o TTA & 28.22 & 24.20 & 28.00 \\
& \cellcolor{blue!10}\textbf{w/ Grounding-TTA} 
& \cellcolor{blue!10}\textbf{34.56} 
& \cellcolor{blue!10}\textbf{29.20} 
& \cellcolor{blue!10}\textbf{31.92} \\
\hline
\multirow{2}{*}{TransVG}
& w/o TTA & 23.80 & 18.38 & 20.39 \\
& \cellcolor{blue!10}\textbf{w/ Grounding-TTA} 
& \cellcolor{blue!10}\textbf{25.08} 
& \cellcolor{blue!10}\textbf{20.35} 
& \cellcolor{blue!10}\textbf{23.25} \\
\hline
\multirow{2}{*}{OneRef}
& w/o TTA & 44.35 & 40.84 & 49.32 \\
& \cellcolor{blue!10}\textbf{w/ Grounding-TTA} 
& \cellcolor{blue!10}\textbf{51.86} 
& \cellcolor{blue!10}\textbf{48.01} 
& \cellcolor{blue!10}\textbf{52.89} \\
\hline
\end{tabular}
\end{table}

\begin{table}[t]
\centering
\small
\setlength{\tabcolsep}{3.5pt}
\renewcommand{\arraystretch}{1.1}
\caption{Computational cost comparison on ReferIt val set under RefCOCO$\rightarrow$ReferIt. All methods run on a single NVIDIA RTX 4090 GPU. CASP$^\dagger$ uses multiple passes over the target split.}
\label{tab:computational_cost}
\begin{tabular}{l|l|c}
\hline
Method & Extra computation & Time (s) \\
\hline
Tent\textsuperscript{†} & n/a & 273 \\
CoTTA\textsuperscript{†} & EMA update & 356 \\
CASP\textsuperscript{†} & IoU tracking & 973 \\
\hline
Ours (w/o Weight.) & masking & 345 \\
\rowcolor{blue!10}
\textbf{Ours} & masking + stab.\ ($K$=10)\textsuperscript{*} & 512 \\
\hline
\end{tabular}

\vspace{2pt}
{\footnotesize \textsuperscript{*}The $K=10$ forward passes are computed in parallel via batching.}
\end{table}

\begin{figure}
    \centering
    \includegraphics[width=1\linewidth]{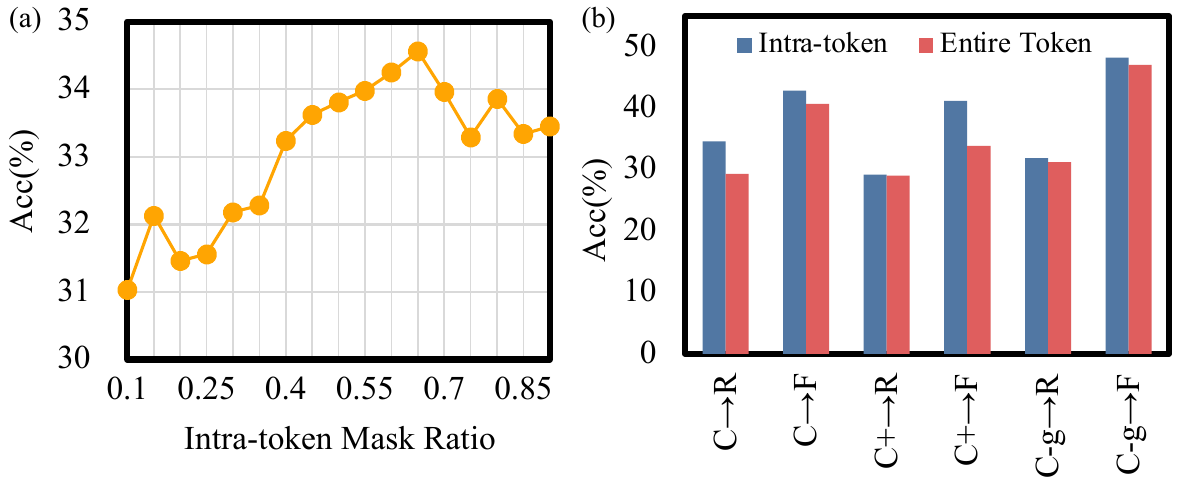}
    \caption{Analysis of the effects of different masking ratios (a) and token masking strategies (b) on adaptation performance.}
    \label{fig:analysis}
\end{figure}

\noindent{\textbf{Masking Strategy Analysis.}} To gain deeper insights into the behavior of our framework, we conduct a detailed analysis to further understand how different components and designs affect performance. First, we conduct experiments on different masking strategies (e.g., feature-level vs.\ input-level masking) and different mask types (e.g., visual, text, and multimodal). The results are reported in Table~\ref{tab:ablation_mask_level}. We observe that feature-level masking outperforms input-level masking across nearly all settings, indicating that partial feature perturbation provides more effective adaptation signals than perturbing raw inputs. Within feature-level masking, multimodal masking achieves the best results, while input-level multimodal masking performs the worst probably due to excessive information loss. This validates our hierarchical approach that preserves richer feature diversity while maintaining complementary learning objectives. 

We conduct our masking layer analysis in Table~\ref{tab:analysis_masking_layers}. We observe that: (1) Masking only the second layer yields suboptimal performance (31.26\% val), as shallow features lack sufficient semantic information. (2) Extending masking to deeper layers generally improves results, with layers 2--5 achieving the best performance on C$\rightarrow$R (34.56\% val, 31.97\% test) and competitive accuracy on R$\rightarrow$C-g (52.75\%, close to 53.02\% for L3--L5), whereas perturbing the final layer L6 directly disrupts box regression (31.55\% val). These results validate our hierarchical design that balances feature diversity across multiple layers while avoiding over-perturbation in deeper semantic layers.

We further analyze the impact of different intra-token masking rates and masking strategies on adaptation performance in Fig.~\ref{fig:analysis}. We vary the mask rate from 0.1 to 0.9 and observe that a moderate rate of 0.65 achieves the best performance. Lower rates may not provide sufficient perturbation for effective adaptation, while higher rates can excessively disrupt feature representations, leading to degraded performance. The results in masking strategy analysis show that intra-token masking consistently outperforms token-level masking. This is because the intra-token masking pattern along feature dimensions ensures layer-wise randomness, which better preserves diverse hierarchical representations as discussed in Sec.~\ref{sec:mask}.

\noindent{\textbf{Adaptive Weighting Strategy Comparison.}} To validate the effectiveness of our internal-state-driven adaptive method, we compare our adaptive weighting method with alternative strategies: (1) Layer-wise weighting, (2) Loss-based weighting, and (3) Dropout-based weighting in Table~\ref{tab:adaptive_strategy}. The detailed information about these strategies is provided in the supplementary material. On RefCOCO$\rightarrow$ReferIt (val), all adaptive strategies improve over fixed equal weighting (33.62\% in Table~\ref{tab:ablation_masking}), whereas on the larger test split, layer-wise and dropout-based heuristics drop slightly below fixed weighting (31.00\% and 30.88\% vs.\ 31.21\%). In contrast, our internal-state-driven approach consistently outperforms all alternatives across all splits, achieving +0.60\% improvement over layer-wise weighting and +0.75\% over the dropout-based strategy on RefCOCO$\rightarrow$ReferIt (val). The superior performance of our divergence-based method stems from a key insight that visual grounding outputs low-dimensional grounding coordinates with highly coupled information, which provides insufficient variance for reliable uncertainty quantification. In contrast, our method extracts uncertainty from localization representation space, which preserves rich multimodal semantic information.

\noindent{\textbf{Difficulty--Divergence Correlation.}} We examine whether the proposed divergence score reflects sample difficulty. We sort target samples by divergence score and group them into five equal-size quantiles from low to high divergence. As shown in Table~\ref{tab:difficulty}, higher-divergence bins consistently correspond to lower IoU and lower accuracy (dropping monotonically from 55.26\% to 9.25\%). This monotonic trend supports the use of internal divergence as a proxy for adaptation difficulty (per-quantile branch synergy analysis is provided in the supplementary material).

\begin{figure*}[t]
    \centering
    \includegraphics[width=0.90\linewidth]{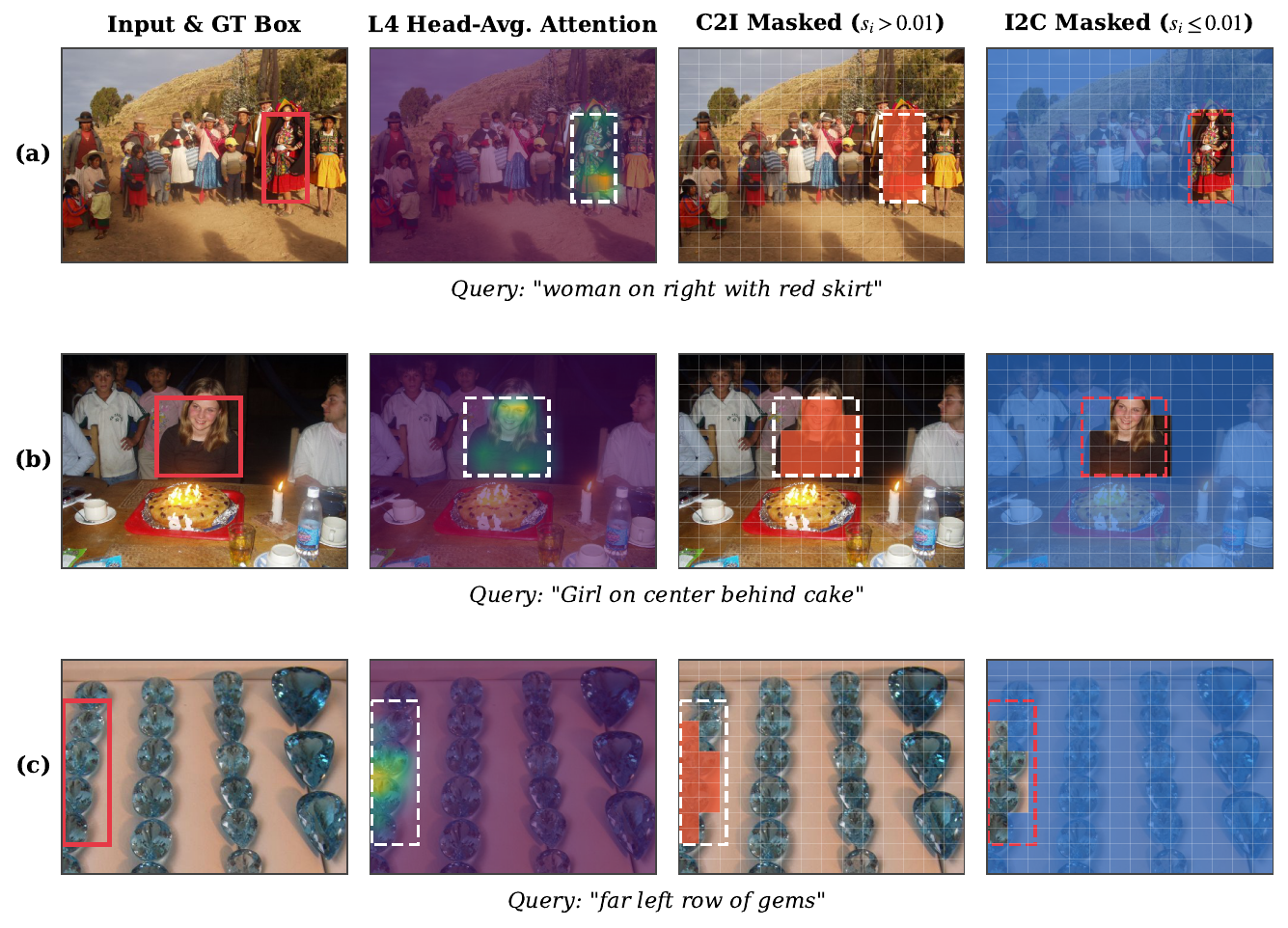}
    \caption{Visualization of attention-guided bi-contextual masking on RefCOCO$\rightarrow$ReferIt. From left to right: input image with ground-truth box (red), L4 head-averaged attention map, C2I masked region ($s_i > 0.01$, warm overlay perturbing target-focused tokens), and I2C masked region ($s_i \leq 0.01$, blue overlay perturbing surrounding contextual tokens while preserving target evidence).}
    \label{fig:bicontext_mask}
\end{figure*}

\noindent{\textbf{Backbone Generality.}} To further verify that Grounding-TTA is not tied to a single grounding backbone, we additionally evaluate it on TransVG and OneRef under three cross-dataset transfer settings: RefCOCO$\rightarrow$ReferIt, RefCOCO+$\rightarrow$ReferIt, and RefCOCOg$\rightarrow$ReferIt. CLIP-VG and TransVG belong to the same general family of specialized grounding models that use separate visual and text encoders followed by cross-modal interaction for direct box regression, but they differ in backbone initialization and representation learning, with CLIP-VG relying on CLIP-based pre-trained features. In contrast, OneRef adopts a more unified single-tower grounding architecture. As shown in Table~\ref{tab:backbone_generality}, Grounding-TTA consistently improves all evaluated backbones across all transfer settings. These results suggest that the proposed adaptation strategy is not restricted to a specific implementation, but generalizes across both different model initializations within the same regression-based grounding paradigm and structurally different specialized grounding backbones.

\noindent{\textbf{Computational Cost.}} To further assess practical deployment efficiency, we report the computational cost comparison in Table~\ref{tab:computational_cost}. Grounding-TTA introduces moderate overhead due to masking and stability estimation, but remains substantially more efficient than multi-epoch refinement methods. In particular, disabling adaptive divergence weighting (\textit{Ours (w/o Weight.)}) takes 345 seconds, while our full method with parallelized stochastic passes requires 512 seconds on ReferIt val, which is notably lower than CASP\textsuperscript{†} while achieving better accuracy.

\subsection{Mechanism Analysis}
\label{sec:mechanism}

\begin{table}[t]
\centering
\small
\setlength{\tabcolsep}{3.5pt}
\renewcommand{\arraystretch}{1.1}
\caption{Comparison of attention-guided bi-contextual masking and random masking under identical perturbation budgets and consistency objectives (Acc@0.5, \%).}
\label{tab:random_masking}
\begin{tabular}{l|cc}
\hline
Masking Strategy & C$\rightarrow$R (val) & R$\rightarrow$C-g (val-g) \\
\hline
No Adapt. & 28.22 & 48.52 \\
Single Random & 31.53 & 51.88 \\
Dual Indep.\ Rand. & 32.52 & 52.32 \\
Comp.\ Rand.\ (RandComp) & 34.03 & 52.16 \\
\rowcolor{blue!10}
\textbf{Ours (Bi-Contextual)} & \textbf{34.56} & \textbf{52.75} \\
\hline
\end{tabular}
\end{table}

\begin{figure*}[t]
    \centering
    \includegraphics[width=0.78\linewidth]{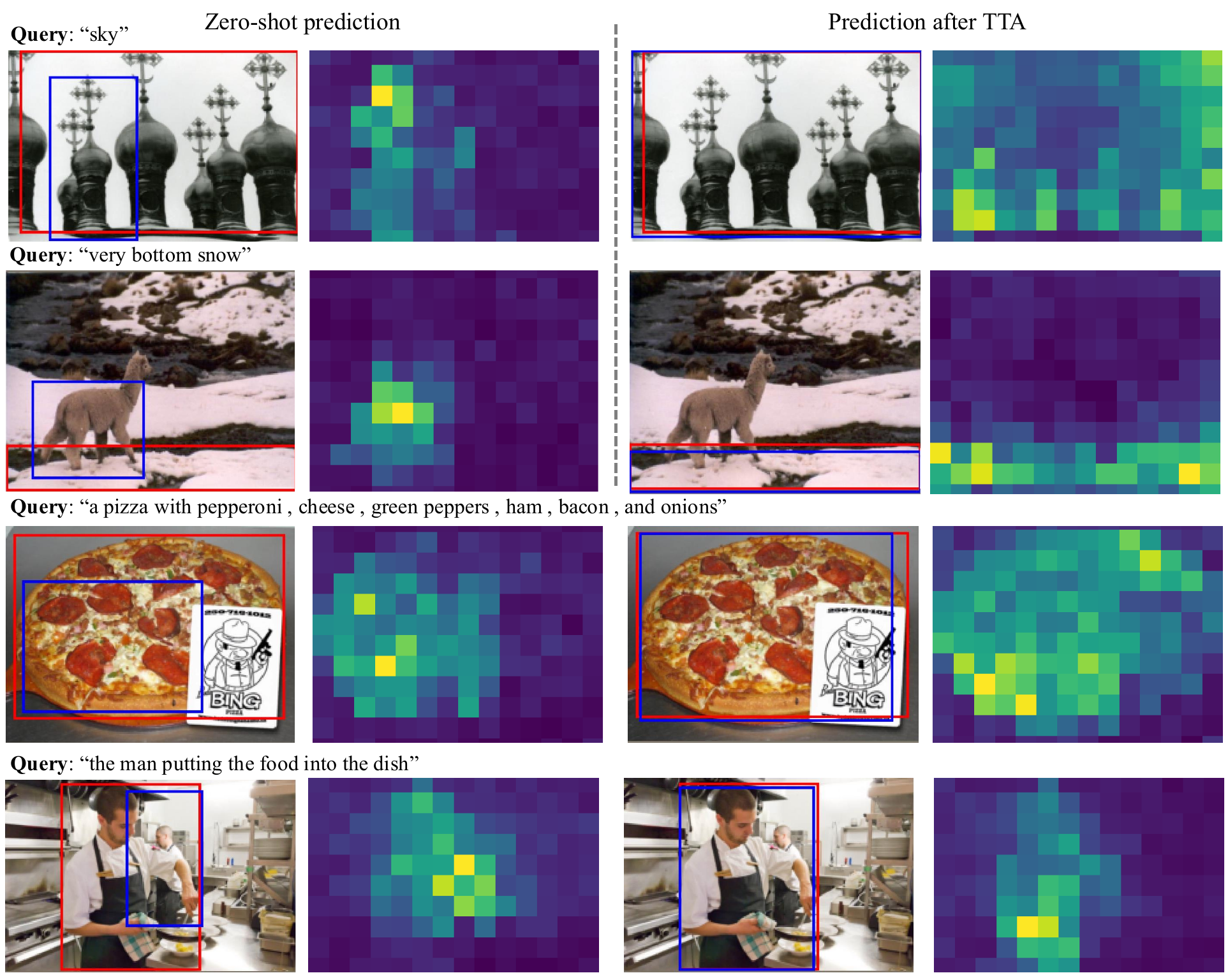}
    \caption{Qualitative comparison between zero-shot predictions and predictions after test-time adaptation, alongside the corresponding localization attention maps. Red boxes denote ground truth and blue boxes denote model predictions.}
    \label{fig:visualization}
\end{figure*}

\begin{table}[t]
\centering
\small
\setlength{\tabcolsep}{2.5pt}
\renewcommand{\arraystretch}{1.1}
\caption{Performance stratified by query contextual complexity comparing Ours against same-budget RandComp using representative (non-exclusive) ReferIt linguistic subsets ($N_{\text{total}}=5{,}842$) and RefCOCOg query-length strata (Acc@0.5, \%).}
\label{tab:semantic_stratification}
\begin{tabular}{l|r|ccc|c}
\hline
Query Type & $N$ & No Adapt. & RandComp & Ours & $\Delta$ \\
\hline
\rowcolor{gray!12}
\multicolumn{6}{l}{\textit{RefCOCO$\rightarrow$ReferIt (val)}} \\
Simple Category & 1,320 & 32.20 & \textbf{44.47} & 43.33 & $-$1.14 \\
Spatial Location & 1,583 & 33.16 & 35.88 & \textbf{37.14} & \textbf{$+$1.26} \\
Inter-Object Rel. & 708 & 23.45 & 25.42 & \textbf{26.27} & \textbf{$+$0.85} \\
Fine-Grained Attr. & 253 & 47.43 & 47.83 & \textbf{50.20} & \textbf{$+$2.37} \\
All Contextual & 3,911 & 28.07 & 31.96 & \textbf{32.86} & \textbf{$+$0.90} \\
\hline
\rowcolor{gray!12}
\multicolumn{6}{l}{\textit{ReferIt$\rightarrow$RefCOCOg (val-g)}} \\
Short ($\leq 5$ words) & 2,215 & 56.25 & 57.65 & \textbf{58.15} & $+$0.50 \\
Long ($\geq 10$ words) & 3,288 & 44.74 & 50.46 & \textbf{50.88} & $+$0.42 \\
\hline
\end{tabular}
\end{table}

\begin{table}[t]
\centering
\small
\setlength{\tabcolsep}{3.0pt}
\renewcommand{\arraystretch}{1.1}
\caption{Spatial alignment of high-attention visual tokens ($s_i > \tau$, $\tau=0.01$) across layers L2--L5 (top) and threshold sensitivity on C$\rightarrow$R val (bottom). GT area is the mean fraction of image patches inside the ground-truth (GT) box (random baseline); In-GT (\%) and In-Pred (\%) are the percentages of high-attention visual tokens falling inside the GT and predicted boxes, respectively; Enrich.\ is the ratio of In-GT to GT area.}
\label{tab:attn_validation}
\begin{tabular}{l|ccc|ccc}
\hline
\multirow{2}{*}{Layer} & \multicolumn{3}{c|}{C$\rightarrow$R (GT: 23.4\%)} & \multicolumn{3}{c}{R$\rightarrow$C-g (GT: 20.5\%)} \\
\cline{2-7}
& In-GT & Enrich. & In-Pred & In-GT & Enrich. & In-Pred \\
\hline
L2 & 50.73 & 2.17$\times$ & 60.80 & 43.49 & 2.12$\times$ & 32.94 \\
L3 & \textbf{61.52} & \textbf{2.63$\times$} & 88.50 & 70.67 & 3.45$\times$ & 88.93 \\
L4 & 58.21 & 2.49$\times$ & 91.23 & \textbf{71.42} & \textbf{3.48$\times$} & \textbf{94.05} \\
L5 & 59.14 & 2.53$\times$ & \textbf{92.52} & 70.37 & 3.43$\times$ & 93.43 \\
\hline
\rowcolor{gray!12}
\multicolumn{7}{c}{\textit{Sensitivity to Threshold $\tau$ on C$\rightarrow$R val (default: 0.010)}} \\
\hline
$\tau$ & 0.002 & 0.005 & \multicolumn{2}{c}{\cellcolor{blue!10}\textbf{0.010}} & 0.020 & 0.050 \\
\hline
Acc (\%) & 32.93 & 34.08 & \multicolumn{2}{c}{\cellcolor{blue!10}\textbf{34.56}} & 33.28 & 33.00 \\
\hline
\end{tabular}
\end{table}

\noindent{\textbf{Attention-Guided vs.\ Random Masking and Contextual Complexity.}}
To verify that the gains of Grounding-TTA stem from semantically meaningful target--context separation rather than generic random perturbation, Table~\ref{tab:random_masking} compares attention-guided bi-contextual masking with three budget-matched random masking baselines on C$\rightarrow$R and R$\rightarrow$C-g. At each masked layer $\ell \in \{2,\dots,5\}$, all random baselines match the exact high-attention token count $k_\ell = |\{i : s_i^{(\ell)} > \tau\}|$ of the sample: \textit{Single Random} applies a single masked branch perturbing $k_\ell$ randomly sampled tokens; \textit{Dual Indep.\ Rand.} constructs two branches that independently sample $k_\ell$ and $N - k_\ell$ random tokens (allowing overlap) under the same multi-level consistency losses and adaptive weighting; and \textit{Comp.\ Rand.\ (RandComp)} randomly partitions tokens into mutually complementary subsets of sizes $k_\ell$ and $N - k_\ell$, differing from Grounding-TTA solely in replacing attention-guided partitioning with random partitioning. Moving from Single Random (31.53\% / 51.88\%) to Dual Indep.\ Rand.\ (32.52\% / 52.32\%) confirms that dual-view perturbation provides stronger regularization than a single masked view. However, random complementary splitting behaves inconsistently across transfers, improving C$\rightarrow$R to 34.03\% while trailing Dual Indep.\ Rand.\ on R$\rightarrow$C-g (52.16\%). In contrast, attention-guided bi-contextual partitioning consistently achieves the best accuracy on both benchmarks (34.56\% and 52.75\%, surpassing RandComp by +0.53\% and +0.59\%).

Table~\ref{tab:semantic_stratification} further dissects where attention guidance outperforms same-budget RandComp by stratifying evaluation queries according to contextual complexity. On ReferIt, we group expressions using semantic cue subsets that separate pure category names (\textit{Simple Category}) from queries involving spatial locations, inter-object relations, fine-grained attributes, or any contextual modifier (\textit{All Contextual}, where subsets may overlap); on RefCOCOg, we stratify by expression length (short $\leq 5$ words vs.\ long $\geq 10$ words). On ReferIt, RandComp slightly outperforms Grounding-TTA on \textit{Simple Category} queries (44.47\% vs.\ 43.33\%), where generic complementary perturbation already provides effective visual regularization for standalone object recognition. By contrast, Grounding-TTA delivers clear gains whenever disambiguation requires contextual cues, outperforming RandComp on \textit{Spatial Location} (+1.26\%), \textit{Inter-Object Rel.} (+0.85\%), \textit{Fine-Grained Attr.} (+2.37\%), and \textit{All Contextual} queries overall (32.86\% vs.\ 31.96\%, +0.90\%). On RefCOCOg, where expressions are richer in descriptive context, both short (+0.50\%) and long (+0.42\%) queries consistently benefit from attention-guided partitioning.

\noindent{\textbf{Spatial Alignment of Attention Partitioning.}}
Table~\ref{tab:attn_validation} examines how the attention partition (Eq.~\eqref{eqn:partition}) behaves spatially across layers L2--L5. Across intermediate and deeper layers (L3--L5), high-attention visual tokens ($s_i > 0.01$, averaging 6--12 patches or 3\%--6\% of image area) concentrate sharply on the target, with 88.5\%--94.1\% falling inside the predicted box and 58.2\%--71.4\% inside the ground-truth box (2.49$\times$--3.48$\times$ above the 20.5\%--23.4\% random area baseline). High attention thus provides a reliable practical cue to target location, while naturally retaining minor spillover outside the ground-truth box. Table~\ref{tab:attn_validation} (bottom) further evaluates five threshold values on C$\rightarrow$R (val). Accuracy exhibits a smooth unimodal peak at the default $\tau=0.010$ (34.56\%): a smaller threshold ($\tau=0.002$, 32.93\%) includes excessive background tokens in $\mathcal{H}_{\text{C2I}}$ and blurs the target--context boundary, whereas a larger threshold ($\tau=0.050$, 33.00\%) leaves $\mathcal{H}_{\text{C2I}}$ overly sparse and weakens C2I adaptation. Fig.~\ref{fig:bicontext_mask} visually illustrates this complementary masking behavior across diverse spatial and relational queries: the warm C2I overlays perturb target-focused patches on the referred person or objects while preserving surrounding cues, whereas the blue I2C overlays perturb the surrounding crowd or background while keeping target evidence intact (additional head-averaging visualizations are provided in the supplementary material).

\noindent{\textbf{Qualitative Visualization.}} Qualitative visualization results are shown in Fig.~\ref{fig:visualization}. Compared with zero-shot predictions, Grounding-TTA yields sharper, better-focused localization attention maps and tighter, semantically better-aligned boxes after adaptation, especially for expressions involving cluttered scenes, ambiguous referents, or heavy contextual dependence.

\subsection{Discussion and Limitations}
In this work, we study test-time adaptation in widely used regression-based visual grounding, where the model predicts target boxes from joint visual-language representations. We consider this setting a natural starting point for studying adaptation under distribution shift, since it provides explicit localization outputs and relatively clear adaptation dynamics. Although our current experiments are conducted on specialized grounding backbones within this formulation, the general principle of bi-contextual consistency learning may be useful beyond the present setting. Two practical directions merit further exploration: (1) when source pre-training lacks explicit spatial or relational annotations (e.g., RefCOCO+) or target scenes exhibit extreme layout shifts, initial cross-modal attention can be noisier, which may bound the accuracy of the initial partition; and (2) extending bi-contextual test-time adaptation to autoregressive MLLM-based grounding architectures, where localization is formulated via discrete coordinate tokens rather than continuous regression, remains an open and promising direction for future study.

\section{Conclusion}
\label{sec:conclusion}
In this work, we formalize an important and previously unexplored setting: Test-time Adapted Grounding, where a pre-trained visual grounding model adapts using only unlabeled test inputs. Based on this setting, we introduce Grounding-TTA, a test-time adaptation framework for visual grounding that targets adapting context-dependent localization rather than the appearance shifts emphasized by traditional TTA. Our methodology comprises: 1) Symmetric Bi-Contextual Self-Consistency Learning to calibrate bidirectional instance--context interactions, comprising both context-to-instance and instance-to-context adaptation; 2) a Hierarchical Intra-token Masking strategy to enforce multi-level semantic consistency; and 3) an Internal-state-driven Adaptive Weighting strategy to balance the two adaptation directions on a per-sample basis.
Across ten cross-dataset benchmarks, seven corruption types, and three grounding backbones, our results show that effective visual grounding adaptation hinges on improving context-dependent localization, not merely mitigating appearance shifts.